\documentclass[
  aps,
  prapplied,
  reprint,
  superscriptaddress,
  longbibliography,
  floatfix
]{revtex4-2}

\usepackage[T1]{fontenc}
\usepackage[utf8]{inputenc}
\usepackage{amsmath,amssymb,bm}
\usepackage{graphicx}
\usepackage{booktabs}
\usepackage{tikz}
\usetikzlibrary{arrows.meta,positioning,calc,backgrounds,fit,shapes}
\usepackage{url}
\usepackage[hidelinks]{hyperref}

\DeclareMathOperator{\diag}{diag}
\DeclareMathOperator{\tr}{tr}
\newcommand{\Win}{\bm{W}_{\mathrm{in}}}
\newcommand{\Wout}{\bm{W}_{\mathrm{out}}}

\begin{document}
\raggedbottom

\title{Reservoir computing plays Super Mario World:\\
a frozen echo state network trained by imitating a save-state planner}

\author{Felix K\"oster}
\email{felix-koester@hotmail.com}
\affiliation{Independent researcher}

\date{\today}

\begin{abstract}
Reservoir computing trains only a linear readout on a fixed random recurrent network and has
mostly been studied on time-series prediction. Here we ask whether this minimal scheme can control
an agent in a real video game. A frozen echo state network of 3000 leaky neurons with local input
weights and a broad range of time scales receives a tile map of the player's surroundings, read
from the working memory of the Super Nintendo game Super Mario World running in an emulator. Only
the $3001\times 8$ weights of a linear readout are trained, in closed form by ridge regression on
soft labels from a look-ahead planner that searches with emulator save-states, in
dataset-aggregation (DAgger) rounds in which the agent itself drives. Without a
reinforcement-learning reward or backpropagation, the agent finishes the level Yoshi's Island~2 on
its own. On seven training levels the best variant reaches $38\pm6\%$ of a level on average over
five random reservoirs (best 48\%), on par with a strong bunny-hopping baseline (35\%). Rewinding
the emulator after the agent's deaths so that the planner labels the rest of the level gives four
times more labels per round but improves the agent only slightly; a taller view helps more. A fair
comparison of feature maps suggests that any benefit of the reservoir comes from its fading memory
rather than its recurrent connections, although the difference is not statistically significant
with five reservoirs. The agent does not transfer to seven held-out levels ($10\%$, below the
baseline's 12\%); we discuss likely causes. We release the code, all trained readouts and videos
of the agent.
\end{abstract}

\maketitle

\section{Introduction}
\label{sec:introduction}

Reservoir computing (RC) separates a recurrent neural network into a fixed, randomly connected
dynamical system, the reservoir, and a trained linear readout~\cite{jaeger2001echo,maass2002real,
lukosevicius2009survey}. Because only the readout is learned, training reduces to a linear
regression that can be solved in closed form, and the reservoir itself can be any physical system
with rich enough dynamics~\cite{appeltant2011information,tanaka2019recent,torrejon2017neuromorphic,
Nakajima2021}. This makes RC attractive for fast learning and for hardware, and it has been
studied extensively for the prediction of chaotic time series~\cite{jaeger2004harnessing,
gauthier2021next,koester2024,Koester2025}, for which the memory and nonlinearity of the reservoir
can be characterised quantitatively~\cite{Dambre2012,Koester2021MMF}. Recent work has also extended
the readout itself, e.g., with attention mechanisms~\cite{koester2024,Koester2025,Koester2025LM,
Koester2026ASRC}.

Control is a harder test. An agent acting in a game must turn a high-dimensional, partially
observed, fast-changing scene into decisions, where a single wrong decision ends the episode and
the data an agent sees depend on its own earlier actions. Deep reinforcement learning (RL) solves
such tasks, e.g., the Atari games of the Arcade Learning Environment~\cite{bellemare2013ale}, with
millions of gradient steps through large networks~\cite{mnih2015human}. Reservoirs have been
combined with RL before~\cite{szita2006rl,chang2020convolutional}, and compact features, from a
random convolutional reservoir~\cite{chang2020convolutional} or from a learned world
model~\cite{ha2018worldmodels}, with a small trained controller can reach good scores in simple
environments. Training only a linear readout with RL rewards is, however, slow and noisy:
the reward does not tell the readout which of its 24{,}000 weights to change.

In this work we instead keep the classical RC recipe, a linear readout fitted by ridge
regression~\cite{hoerl1970ridge}, and obtain the targets from a teacher. The teacher is a
look-ahead planner that uses the emulator's ability to save and restore its full state, a
resource that is available during training but not at play time, similar to planning-based
teachers for Atari games~\cite{guo2014atari} and to exploration by state restoration~\cite{ecoffet2021first}.
Plain imitation of such a teacher (behavioural cloning~\cite{pomerleau1989alvinn}) suffers from
compounding errors: the student drifts into states the teacher never visited~\cite{ross2010efficient}. Dataset aggregation
(DAgger)~\cite{ross2011dagger} addresses this by letting the student drive while the teacher
labels the visited states. We add \emph{rescues}: when the student dies, the emulator and the
reservoir are rewound and the teacher takes over for a moment, so that each round also produces
labels from the later parts of a level.

As a test bed we use the Super Nintendo game Super Mario World (SMW, 1990), run in the
stable-retro emulator~\cite{stableretro,nichol2018gotta}. Platform games have a long history as AI
benchmarks~\cite{karakovskiy2012mario}, and SMW levels are long (half a minute or more of
play), varied, and full of hazards that need precisely timed jumps, which makes them a demanding
control problem for a reservoir whose only memory is its own fading dynamics. Instead of pixels,
the agent receives a coarse tile map of its surroundings read directly from the game's working
memory, which keeps the input small and interpretable.

Our main findings are: (i) a frozen reservoir with a closed-form linear readout learns to play
the real game and finishes a complete level without any reinforcement-learning reward or
backpropagation, reliably over
random reservoirs; (ii) rescues remove the data bottleneck of plain DAgger but buy only a small
improvement, while a taller view helps more; (iii) on the levels it was trained on, the best
variant is on par with a strong constant-action baseline on average and exceeds it with the
better reservoirs, with a large spread between random reservoirs; (iv) it does not generalise to
unseen levels, in line with the large number of training levels deep RL agents need for
generalisation~\cite{cobbe2019quantifying,cobbe2020procgen,kirk2023survey}; and (v) a fair
comparison of feature maps suggests that what the reservoir adds comes from its fading memory
rather than its recurrent connections, although with five reservoirs per variant this trend is not
statistically significant.

\section{Results}
\label{sec:results}

\subsection{Scheme overview}

\begin{figure*}[t]
\centering
\begin{tikzpicture}[
  font=\small,
  box/.style={draw, rounded corners=2pt, align=center, inner sep=4pt, fill=white},
  arr/.style={-{Stealth[length=2.2mm]}, line width=0.7pt},
  lab/.style={font=\scriptsize, align=center, text=black!70},
]
\node[inner sep=0] (game) at (0,0) {\includegraphics[width=3.1cm]{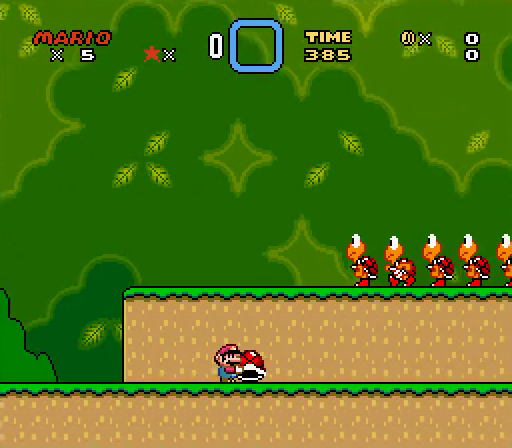}};
\node[lab, above=1pt of game.north west, anchor=south west] {SNES emulator};
\node[inner sep=0, right=1.25cm of game] (grid) {\includegraphics[width=3.0cm]{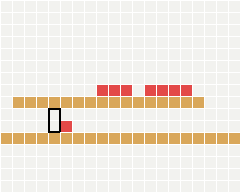}};
\node[lab, above=1pt of grid] {tile map, $16\times20\times5$ + 4 scalars};
\draw[arr] (game.east) -- node[lab, above] {read} node[lab, below] {WRAM} (grid.west);
\begin{scope}[shift={($(grid.east)+(2.6,0)$)}]
  \pgfmathsetseed{7}
  \foreach \i in {1,...,22} {
    \pgfmathsetmacro{\r}{0.25+0.95*sqrt(rnd)}
    \pgfmathsetmacro{\a}{360*rnd}
    \coordinate (n\i) at (\a:\r);
  }
  \foreach \i/\j in {1/5,2/9,3/14,4/18,5/11,6/2,7/20,8/13,9/17,10/3,11/22,12/6,13/1,14/8,15/19,16/4,17/12,18/7,19/10,20/15,21/16,22/21,3/7,9/12,15/2,18/22} {
    \draw[black!35, line width=0.35pt, -{Stealth[length=1mm]}] (n\i) -- (n\j);
  }
  \foreach \i in {1,...,22} {
    \pgfmathsetmacro{\c}{mod(\i*37,100)}
    \fill[blue!\c!orange!80!white, draw=black!60, line width=0.3pt] (n\i) circle (2.1pt);
  }
  \node[draw, circle, minimum size=2.75cm, black!50, line width=0.6pt] (res) at (0,0) {};
\end{scope}
\node[lab, below=1pt of res] {frozen reservoir, $N=3000$, $\lambda_i\in[0.05,1]$};
\draw[arr] (grid.east) -- node[lab, above] {local} node[lab, below] {$\Win$} (res.west);
\node[box, right=1.0cm of res] (ro) {linear readout\\[1pt] $\bm{s}=\Wout^{\top}[\bm{x};1]$};
\draw[arr] (res.east) -- node[lab, above] {$\bm{x}(t)$} (ro.west);
\node[box, right=0.7cm of ro] (btn) {buttons\\[1pt] $a=\arg\max_a s_a$\\[-1pt] {\scriptsize held 4 steps}};
\draw[arr] (ro.east) -- (btn.east -| btn.west);
\draw[arr, rounded corners=4pt] (btn.south) -- ++(0,-1.95) -| node[lab, pos=0.25, below] {controller input: a new choice every 4 steps (7.5 per second)} (game.south);
\node[box, fill=black!4, above=1.7cm of ro.north, anchor=south, xshift=0.6cm] (teacher) {look-ahead teacher (training only)\\[1pt]
  {\scriptsize save state $\rightarrow$ try 6 actions $\times$ 5 continuations $\rightarrow$ restore}};
\draw[arr, dashed] ($(game.north east)+(-0.5,0)$) |- node[lab, pos=0.75, above] {emulator save-states} (teacher.west);
\draw[arr, dashed] (teacher.south -| ro.north) -- node[lab, right, align=left] {soft targets $\bm{y}(t)$,\\ridge regression} (ro.north);
\end{tikzpicture}
\caption{Scheme overview. The emulator runs Super Mario World. After every step (two frames) the
tile map around Mario is read from the game's working memory (WRAM) and fed into a frozen echo
state network whose neurons see local patches of the map and have leak rates spread over a factor
of 20. A linear readout scores eight button combinations; the best one is pressed and held for
four steps. During training, a planner that restores emulator save-states scores every action
(dashed path); these scores are the regression targets of the readout. No reinforcement-learning
reward and no gradient-based training are used.}
\label{fig:scheme}
\end{figure*}

Figure~\ref{fig:scheme} summarises the approach. The game runs in an emulator; one environment
step advances two frames (30 steps per second), and the agent chooses a new action every fourth
step (7.5 times per second). The agent does not see pixels.
Instead, after every step a tile map of the region around Mario is read from the game's working
memory [Sec.~\ref{sec:methods:obs}] and drives a frozen echo state network [Sec.~\ref{sec:methods:res}].
A linear readout maps the reservoir state to a score for each of eight button combinations,
and the agent presses the best combination for four steps. The readout is the only trained
component; its $3001\times 8$ weights are fitted by ridge regression to targets produced by a
look-ahead teacher [Sec.~\ref{sec:methods:teacher}], in DAgger rounds where the agent itself
plays [Sec.~\ref{sec:methods:dagger}]. We train on seven levels (Yoshi's Island 1, 2 and 4, Donut
Plains 1, 4 and 5, Forest of Illusion 1) and evaluate both on these and on seven levels that are
never labelled (Forest of Illusion 3 and 5, Vanilla Dome 3 and 5, Chocolate Island 2, Bridges 2,
Yoshi's Island 3). The performance measure is progress, the furthest horizontal position reached
as a fraction of the level length, where 0.95 means the goal was reached.

\subsection{What the reservoir sees}

\begin{figure}[t]
\centering
\includegraphics[width=\columnwidth]{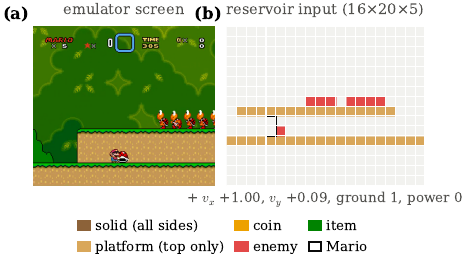}
\caption{Input representation. (a) Emulator screen at step 72 of the agent's run through Yoshi's
Island~2: Mario carries a Koopa shell below a ledge with a row of Koopa Troopas. (b) The
observation the reservoir receives at the same step: a $16\times20$ map of 16-pixel tiles with
Mario's feet at row 10 and column 4 (black frame), one-hot over five channels, plus four
scalars. \emph{Solid} tiles block from all sides (blocks, pipes, walls; none in view here).
\emph{Platform} tiles carry Mario from above but let him pass from below and from the sides. In
Yoshi's Island~2 both the ground and the raised tan ledges are of this kind: their top row is
tile 0x100, and the dirt underneath is passable decoration (tile 0x03F) and therefore empty.}
\label{fig:input}
\end{figure}

Fig.~\ref{fig:input} compares the emulator screen with the input at the same moment. The map
moves with Mario, so a given input unit always refers to the same position relative to him,
similar to the egocentric grids of the Mario AI benchmark~\cite{karakovskiy2012mario}. Tiles are
classified by their number in the level's tile table, and sprites (enemies, power-ups) are placed
at their positions [Table~\ref{tab:ram}]. Together with Mario's horizontal and vertical speed,
whether he is on the ground and whether he is powered up, the $16\times 20$ map gives
$1604$ inputs. The representation is coarse: it does not distinguish enemy types and has no
explicit notion of time, so dynamics such as the direction of a moving enemy or the phase of a
jump must be inferred by the reservoir from the sequence of inputs. Every sprite that is not a
power-up lands in the \emph{enemy} channel, including shells. In Fig.~\ref{fig:input} Mario
carries a shell: the agent holds the run button almost all the time, and in SMW running into a
stunned shell with the run button held picks it up. The carried shell appears as an enemy tile
directly in front of Mario. Only its behaviour tells it apart from a real threat: it stays at a
fixed offset from Mario for as long as he carries it.

\subsection{Learning from the teacher}

\begin{figure*}[t]
\centering
\includegraphics[width=\textwidth]{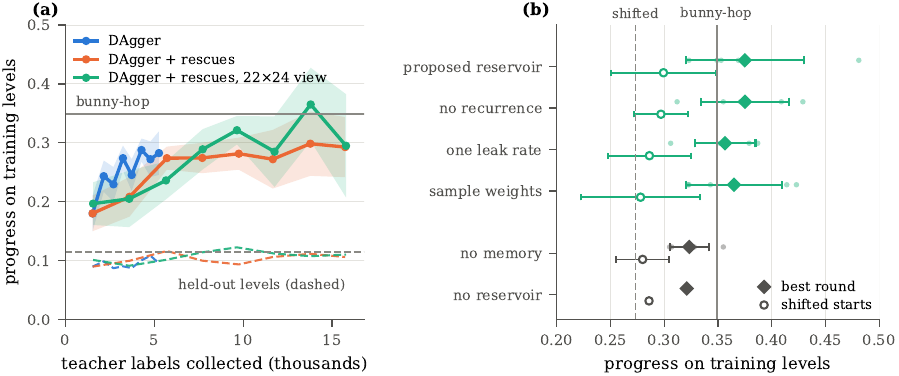}
\caption{What training and the reservoir contribute. (a) Progress of the agent playing alone on
the seven training levels against the number of teacher labels collected, for plain DAgger, DAgger
with rescues and DAgger with rescues and a taller $22\times24$ view. Points are DAgger rounds 0--7
(the first point of each line is round 0, the readout fitted on the teacher's demonstrations only);
lines are means over five random reservoirs (seeds 0--4), bands $\pm$ one standard deviation;
dashed lines the seven held-out levels. Gray: bunny-hopping on training (solid) and held-out
(dashed) levels. (b) Fair comparison of feature maps on the best setup (rescues, $22\times24$ view,
eight rounds; Sec.~\ref{sec:ablation}), grouped by whether the features carry a memory of past
inputs (green: with memory; gray: without): best round on the training levels (diamonds; small dots are single reservoirs) and the same
readouts started after waiting 7--31 steps (circles); bars $\pm$ one standard deviation. Gray
lines: bunny-hopping from the original (solid) and the shifted starts (dashed).}
\label{fig:training}
\end{figure*}

In round 0 the teacher plays all seven training levels and labels every fourth step; it reaches
the goal on four of them and averages 0.79 progress. Its labels are dominated by
``run right'' (59\%) and ``run right and jump'' (23\%); the remaining actions are needed in
rare but critical moments. The readout fitted to these 1526 labels already plays, but only
reaches $0.18\pm0.03$ of the training levels (mean and standard deviation over five reservoirs),
dying early at the first hazard that was handled differently by the teacher
[Fig.~\ref{fig:training}(a), first points].

In the following rounds the agent drives, with the teacher's action executed at a decision with
probability $\beta_k=0.5^k$. Because the agent dies early, plain DAgger adds only about 530 labels
per round, almost all from the first tenth of each level, and
its training progress levels off at $0.28\pm0.02$ (mean over the last three rounds). With
rescues, a death in a labelled episode rewinds both the emulator and the reservoir by two seconds
and lets the teacher drive past the danger before handing control back. One round then covers
most of each level and adds about 2030 labels, three times more data after eight rounds. The
agent improves only slightly [Fig.~\ref{fig:training}(a), orange vs blue], to $0.29\pm0.03$ over the last three rounds and
$0.33\pm0.04$ in the best round. The agreement with the teacher's choice stays between 0.37 and 0.51 in
all variants and rounds, so the readout reproduces the teacher's preferences
only coarsely, partly because the teacher often rates several actions equally and breaks the tie
arbitrarily.

A taller and wider view ($22\times24$ tiles, 12 rows above Mario's feet, 2644 inputs) gives the
best variant, with $0.32\pm0.07$ over the last three rounds and $0.38\pm0.06$ in the best round
(green). In a high jump Mario rises out of the 16-row view and the reservoir loses sight of the
ground it has to land on; the taller view removes this blind spot. The spread between random
reservoirs is large: with the same data protocol, the best round ranges from 0.32 to 0.48. On the
held-out levels all three variants stay at 0.09--0.12 in every round.

\subsection{Playing the levels}

\begin{table}[b]
\caption{Mean progress (fraction of the level) on the seven training and seven held-out levels,
and whether Yoshi's Island~2 (YI2) is finished; no student finishes any other level, and progress
can reach 1 without finishing. Students: mean $\pm$ standard deviation over five random
reservoirs of the best DAgger round by training progress (seed 0 in parentheses). Selecting the
round on the training levels is optimistic; the means over the last three rounds are 0.28, 0.29
and 0.32. The held-out levels are never used for selection. Emulator and reservoir are
deterministic, so every episode is exactly reproducible.}
\label{tab:results}
\begin{ruledtabular}
\begin{tabular}{lccc}
agent & training & held-out & YI2 \\
\colrule
hold right                 & 0.09 & 0.08 & no \\
bunny-hop                  & 0.35 & 0.12 & yes \\
round 0 (teacher data)     & $0.18\pm0.03$ & $0.09\pm0.01$ & 0/5 \\
DAgger                     & $0.30\pm0.02$ (0.29) & $0.10\pm0.01$ & 4/5 \\
+ rescues                  & $0.33\pm0.04$ (0.40) & $0.11\pm0.02$ & 5/5 \\
+ rescues, $22\times24$     & $\mathbf{0.38\pm0.06}$ (0.48) & $0.10\pm0.01$ & 5/5 \\
teacher                    & 0.79 & 0.56 & yes \\
\end{tabular}
\end{ruledtabular}
\end{table}

\begin{figure*}[t]
\centering
\includegraphics[width=\textwidth]{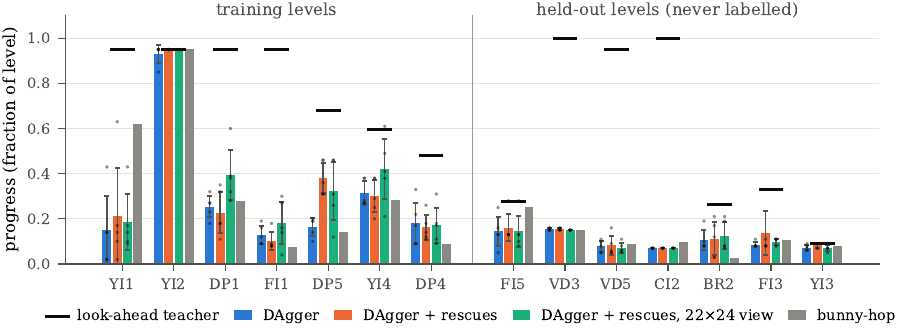}
\caption{Progress per level for the three students: mean over five random reservoirs (best
round of each), error bars $\pm$ one standard deviation, dots the single reservoirs. Gray: the
bunny-hop baseline; black ticks: the look-ahead teacher playing alone. Progress is capped at 1; on
VD3 and CI2 the teacher passes the estimated end of the level without reaching the goal. Level abbreviations: YI Yoshi's Island, DP Donut Plains,
FI Forest of Illusion, VD Vanilla Dome, CI Chocolate Island, BR Bridges.}
\label{fig:levels}
\end{figure*}

Table~\ref{tab:results} and Fig.~\ref{fig:levels} compare the students with two constant-action
baselines. Holding ``run right'' fails at the first enemy or gap (0.09). Bunny-hopping, i.e.\
running right while pressing jump for 12 of every 14 steps, is a much stronger baseline than one
might expect (0.35): a jump starts only on a fresh button press in SMW, and constant hopping clears
most early obstacles, including all of Yoshi's Island 2. Any useful agent has to beat this floor.

On average over reservoirs, the best variant is on par with this floor (0.38 vs 0.35); the 95\%
confidence interval of its mean over the five reservoirs (Student's $t$, 0.30--0.45) contains the
baseline, three of its five reservoirs are above it, and plain DAgger stays below it with all five.
Per level the picture is clearer [Fig.~\ref{fig:levels}]: averaged over reservoirs, the best
variant beats bunny-hopping on five of the seven training levels, for example on Donut Plains 1
(0.39 vs 0.28) and Yoshi's Island 4 (0.42 vs 0.28), where it has to wait for and time jumps over
moving obstacles, and ties on Yoshi's Island 2. Its mean is pulled down by Yoshi's Island 1 alone
(0.19 vs 0.62), a level full of enemies that constant hopping happens to clear. The best single
reservoir reaches 0.60 on Donut Plains 1 and 0.61 on Yoshi's Island 4. Every reservoir trained with
rescues finishes Yoshi's Island 2; no student finishes any other level. On the held-out levels all students stay at about 0.10, below bunny-hopping
(0.12): the readout has learned these levels, not yet the game. The held-out levels are harder, but not
out of reach: the teacher, which plans every decision anew, reaches 0.56 on them and finishes
Vanilla Dome 5.

\begin{figure*}[t]
\centering
\includegraphics[width=0.497\textwidth]{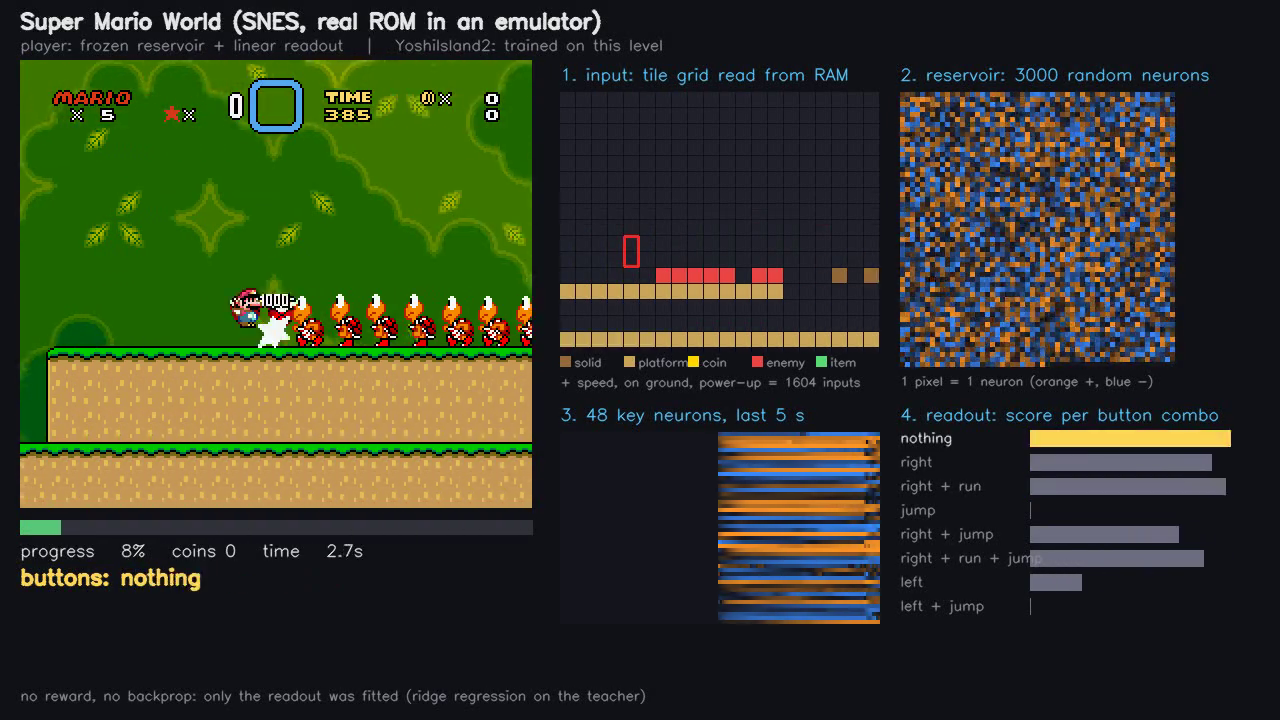}\hfill
\includegraphics[width=0.497\textwidth]{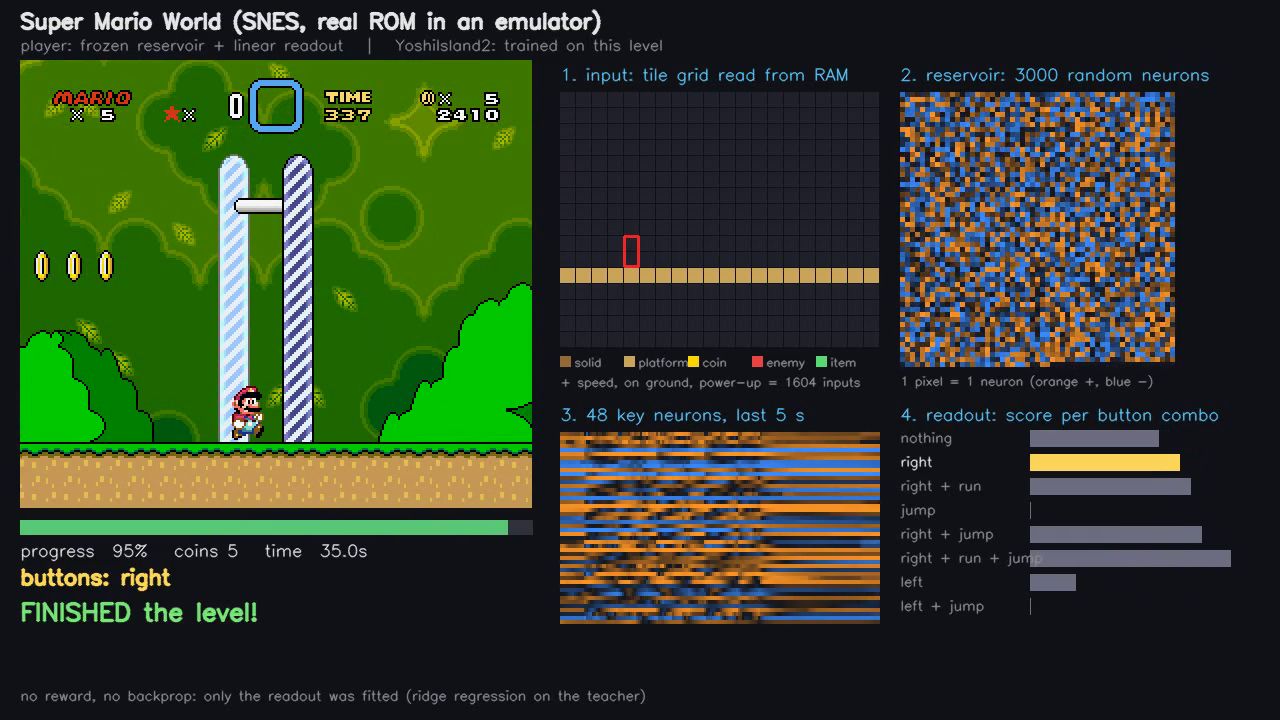}
\caption{Two frames of the video of the agent (plain DAgger, round 2) playing Yoshi's Island 2,
which it finishes in 35~s of game time. Each frame shows the emulator screen, the input map, the
states of all 3000 neurons, the recent history of the 48 neurons with the largest readout
weights, and the readout's score for every button combination. Left: after 2.7~s; the shell
Mario has carried since step 57 has just hit a Koopa Troopa, knocking both out
(1000 points). Right: end of the level. The full video is available with the code.}
\label{fig:video}
\end{figure*}

Figure~\ref{fig:video} shows two frames of a video of the first student that finished a level;
it plays the 1051 steps of Yoshi's Island 2 without any intervention. The video shows the
reservoir's response to the scene and the readout's scores at every step.

\subsection{Inside the reservoir during a run}

\begin{figure*}[t]
\centering
\includegraphics[width=\textwidth]{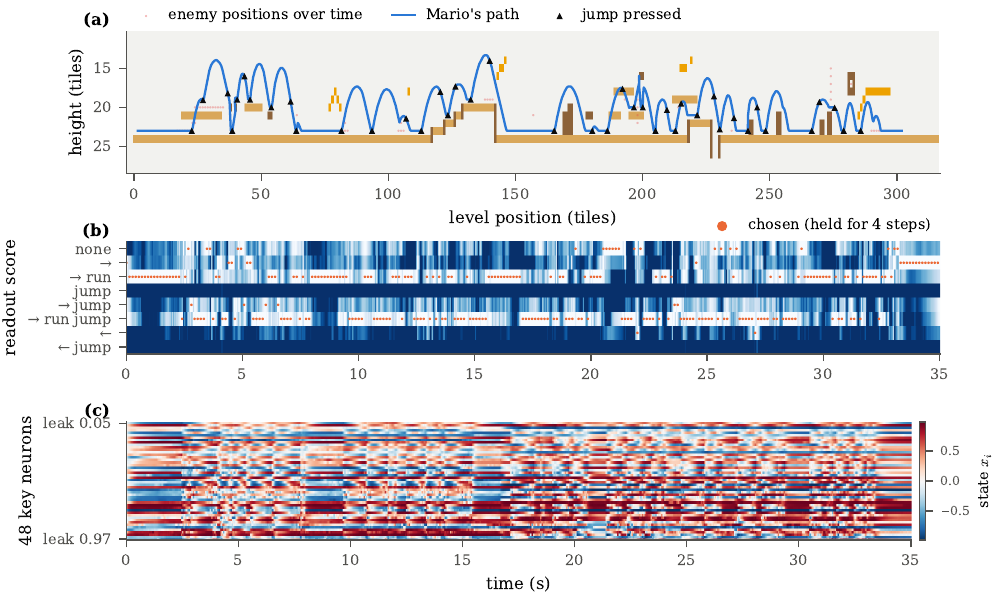}
\caption{One complete run through Yoshi's Island 2 (plain DAgger student). (a) The level
reconstructed from the agent's own input maps, with Mario's path and the positions where a jump
was started. Red dots mark where enemies appeared in the input over time. (b) Readout scores of the
eight button combinations relative to the best one at each step (white: best; dark: at least 0.6
lower) and the chosen combination (orange). (c) States of the 48 neurons with the largest readout
weights, sorted by leak rate (slowest on top).}
\label{fig:episode}
\end{figure*}

Figure~\ref{fig:episode} follows one complete run. The level map in panel (a) is assembled only
from the agent's inputs, so it shows the world as the reservoir receives it. The agent runs and
starts jumps at ledges, gaps and enemies, and often keeps hopping through groups of enemies. The
readout scores in panel (b) show that the decision is usually between ``run right'' (38\% of the
decisions) and ``run right and jump'' (43\%); ``nothing'' (8\%) is chosen mainly around 20~s,
where the agent waits before a group of obstacles. The jump-only and left-jump combinations are never chosen: the teacher never tries them,
so their targets are always zero. Panel (c) shows that slow neurons (top) change on the time scale
of seconds, while fast neurons (bottom) follow individual jumps and landings.

\subsection{Memory of the reservoir}

\begin{figure*}[t]
\centering
\includegraphics[width=\textwidth]{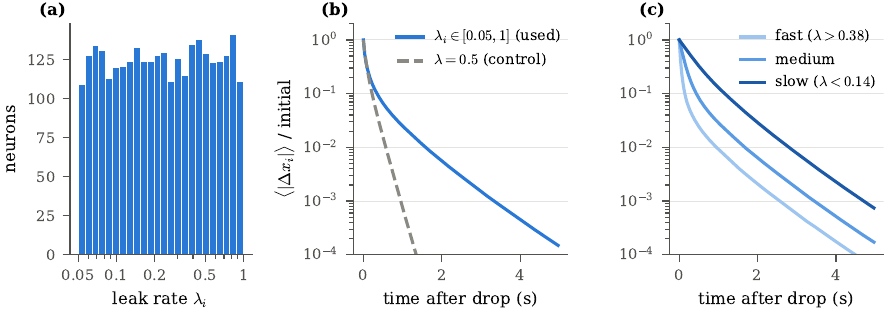}
\caption{Fading memory on the agent's own input streams. (a) Leak rates of the 3000 neurons,
drawn log-uniformly from $[0.05, 1]$. (b) Mean absolute difference of the reservoir state after
one input frame is replaced by zeros, normalised to its value at the time of the change and
averaged over 54 moments in nine recorded episodes, for the reservoir used here and a control with a
single leak rate of 0.5 (same weights). (c) The same for the fastest, middle and slowest third
of the neurons.}
\label{fig:memory}
\end{figure*}

The reservoir's only memory is its own fading dynamics. To quantify how long an input
influences the state, we drop single input frames (replace the observation by zeros) at random
moments of the recorded runs and follow the difference between the perturbed and unperturbed
states [Fig.~\ref{fig:memory}]. With the spread of leak rates used here, the difference falls
to 1\% of its initial value after 1.6~s and to 0.1\% after 3.4~s; for a control reservoir with
the same weights and a single leak rate of 0.5 this takes 0.6~s and 1.0~s. The slowest third
of the neurons ($\lambda_i<0.14$) keeps 13\% of the perturbation after one second and reaches
1\% only after 2.8~s, while the fastest third ($\lambda_i>0.38$) forgets within a second
[Fig.~\ref{fig:memory}(c)]. The reservoir thus offers the readout a memory of one to three
seconds, roughly the duration of a jump or of an enemy's approach. Longer dependencies, such as
remembering an enemy that has left the view, are beyond it.

\subsection{What the reservoir contributes}
\label{sec:ablation}

To separate what the reservoir contributes, we retrained the best setup with variants that change
only the feature map or the sample weighting, each with the same five seeds and otherwise identical
data protocols [Fig.~\ref{fig:training}(b)]: no reservoir, i.e.\ the readout acts on the observation
itself; no memory, i.e.\ no recurrent connections and leak rate 1, so the features are a random
nonlinear projection of the current input; no recurrence, i.e.\ the leak rates of the proposed
reservoir but no recurrent connections, so every neuron keeps a fading trace of its own input
patch; one leak rate of 0.5 for all neurons; and the proposed reservoir with the intended sample
weighting, the spread taken over the six actions the teacher tries. In addition, every trained
readout was played from shifted starts: Mario waits 7, 15, 23 or 31 steps before the agent takes
over, so enemies and timing differ from the episodes the agent was trained on.

Memory is the one ingredient whose removal lowers the result. Without it the agent reaches
$0.32\pm0.02$ (mean of the last three rounds $0.27\pm0.02$), the lowest of all variants, against
$0.38\pm0.06$ ($0.32\pm0.07$) for the proposed reservoir. With five reservoirs this difference is
not statistically significant (Welch's $t$-test, $p=0.14$), so it is a trend rather than an
established effect. The recurrent connections and the spread of time scales make no measurable difference:
without recurrent connections the agent reaches $0.38\pm0.04$, with a single leak rate
$0.36\pm0.03$. The intended sample weighting does not help on the training levels either
($0.37\pm0.04$) and raises held-out progress only slightly (0.13 vs 0.10). Without any reservoir,
the readout on the observation itself reaches 0.32 (a single run, as there are no random weights;
last three rounds 0.30), the level of the variant without memory, and unlike every reservoir
variant it does not finish Yoshi's Island~2 in its best round (0.85).
Taken together, the results suggest that for this task the useful property of the reservoir, if
any, is a fading memory of its local input features over the last second or two
[Fig.~\ref{fig:memory}], not its recurrent dynamics; confirming this would need more reservoirs
per variant.

From shifted starts, all variants lose progress and end up close together (0.28--0.30); so does
bunny-hopping (0.35 to 0.27). In Super Mario World a few frames of delay change how enemies and
jumps line up, for a learned and a fixed policy alike. The agents' advantage over bunny-hopping
on the training levels is therefore small (0.01--0.03) once the start is not the one they were
trained from.

\section{Discussion}
\label{sec:discussion}

We have shown that a frozen echo state network with a linear readout, fitted in closed form,
can play a real video game from a compact symbolic input: it finishes a complete level of Super
Mario World with every random reservoir we tried, and its best variant is on par with a strong
constant-action baseline on the levels it was trained on, above it with the better reservoirs.
All of this is achieved with $24{,}008$ trained parameters, no reinforcement-learning reward and no
backpropagation. Fitting the readout takes seconds; training time is dominated by the teacher's
look-ahead in the emulator.

Five results stand out. First, more data alone helps little. Plain DAgger produces labels only
from the start of each level because the student dies early; rewinding after deaths triples the
data, but the agent improves only from 0.28 to 0.29 (last three rounds). We have not established
why; plausible reasons are that once the whole level is labelled the readout, the input and the
teacher's labels limit the agent rather than the amount of data, that the many additional samples
from easy stretches dilute the few critical moments, and that the teacher's labels are ambiguous
(it often rates several actions equally and breaks ties arbitrarily).
Second, the input window matters: a view that is too small hides the landing point of high
jumps, and enlarging it gave the largest gain we found. Third, the random reservoir matters as much
as the training variant: with identical data protocols, the best round varies from 0.32 to 0.48
between five reservoirs, and our first run happened to be the best of the five. Results of reservoir
agents should therefore be reported over several random reservoirs. Fourth, the student does not
generalise to unseen levels. We see three likely causes, none of which is tested here. Seven
training levels are very few by the standards of generalisation studies in RL, where agents need
hundreds to thousands of levels to transfer~\cite{cobbe2019quantifying,cobbe2020procgen,
kirk2023survey}. The teacher's labels depend on the limits of its fixed one-second macros: it
cannot plan around moving platforms or walls of turn blocks, finishes only four of the seven
training levels, and often rates several actions as equally good. And the input map itself is
imperfect [Sec.~\ref{sec:methods:obs}]: it misses water, lava and spikes, treats slopes as walls
and does not distinguish enemy types, errors that matter more on unseen levels than on levels
whose labels can be memorised. Fifth, the comparison of feature maps
[Sec.~\ref{sec:ablation}] points to fading memory as the reservoir's useful ingredient: leaky
neurons without recurrent connections do as well as the full reservoir, while random features
without memory, or no reservoir at all, fall below bunny-hopping (0.32 vs 0.35). The difference is
not significant with five reservoirs, so this is a hypothesis for further work rather than a
result. If it holds, it is encouraging for physical implementations, since leaky integration is
much easier to build than a recurrent network with controlled spectral radius, and it means that
this task does not yet exercise the richer dynamics a recurrent reservoir offers.

The comparison with bunny-hopping is instructive. A constant, open-loop policy already gets about
a third of the way through the training levels on average (0.35) and finishes one of them, and a
learned agent that is only slightly better than this floor can look impressive in a video. We therefore recommend reporting such baselines for platform games,
together with per-level results, as we do here.

Several extensions follow naturally. On the input side, an object-based representation (enemy
types, velocities, the exact positions of moving platforms) would remove ambiguities the tile map
leaves to the reservoir's memory. On the readout side, the attention-enhanced readouts that
improved reservoir prediction~\cite{koester2024,Koester2025,Koester2025LM} could adapt the
weighting of neurons to the situation. On the training side, many more levels and a stronger
teacher are needed to test whether a reservoir agent can learn the game rather than its levels.
Because only the readout is trained, the same scheme could also run with a physical
reservoir~\cite{appeltant2011information,tanaka2019recent} in the loop.

\section{Methods}
\label{sec:methods}

\subsection{Emulator and observation}
\label{sec:methods:obs}

\begin{table}[t]
\caption{Game state read from the SNES working memory (addresses from the community RAM
map~\cite{smwcentral_ram}; stable-retro places WRAM after 10\,240 bytes of other memory).}
\label{tab:ram}
\begin{ruledtabular}
\begin{tabular}{ll}
address & content \\
\colrule
\texttt{\$94}, \texttt{\$96} & Mario's $x$, $y$ position (16 bit, pixels) \\
\texttt{\$7B}, \texttt{\$7D} & horizontal, vertical speed (signed) \\
\texttt{\$13EF}, \texttt{\$1471} & on ground, on a sprite platform \\
\texttt{\$19}, \texttt{\$71} & power-up state, animation (9: dying) \\
\texttt{\$1493}, \texttt{\$13C6} & level end (goal tape, boss) \\
\texttt{\$5D} & number of screens of the level \\
\texttt{\$7EC800}, \texttt{\$7FC800} & Map16 tile table, low and high byte \\
\texttt{\$14C8}, \texttt{\$9E} & sprite status and number (12 slots) \\
\texttt{\$E4}/\texttt{\$14E0}, \texttt{\$D8}/\texttt{\$14D4} & sprite $x$, $y$ position \\
\texttt{\$1426} & message box open \\
\end{tabular}
\end{ruledtabular}
\end{table}

We use the US version of Super Mario World in stable-retro 1.0.1~\cite{stableretro}, starting
each level from the save-state that stable-retro provides for it. The game ROM is not
distributed; users have to provide their own copy. An environment step holds one of eight button
combinations for two frames: none, right, right+run, jump, right+jump, right+run+jump, left and
left+jump. Message boxes, which freeze the game until a button is pressed, are closed
automatically.

After every step we read the game state listed in Table~\ref{tab:ram}. For a view of $R\times C$
tiles with Mario's feet at row $r_0$ and column $c_0$, the cell $(r,c)$ corresponds to the level
tile
\begin{equation}
t_y = \left\lfloor \tfrac{y+24}{16} \right\rfloor - r_0 + r,\qquad
t_x = \left\lfloor \tfrac{x+8}{16} \right\rfloor - c_0 + c ,
\end{equation}
whose tile number is $m = M_\mathrm{lo}[i] + 256\, M_\mathrm{hi}[i]$ with
$i = 432\lfloor t_x/16\rfloor + 16\,t_y + (t_x \bmod 16)$ in the Map16 table of horizontal
levels. Numbers $0\mathrm{x}100$--$0\mathrm{x}110$ are ledges (\emph{platform}), higher numbers
blocks, pipes and slopes (\emph{solid}), $0\mathrm{x}2\mathrm{B}$--$0\mathrm{x}2\mathrm{D}$ coins,
and all other numbers are treated as empty. This rule is a simplification. Writing each of the
512 tiles into a running level and reading the game's collision flags later confirmed it for
the ledge and ground tiles that make up most of the training levels. Elsewhere it misses water,
lava and spikes, treats slopes as walls, and marks some passable decoration as solid. Active
sprites (status $\geq 8$) are entered in the
\emph{item} channel if they are power-ups and in the \emph{enemy} channel otherwise (Yoshi and the
goal tape are ignored). The observation is
\begin{equation}
\bm{u}(t) = \bigl[\operatorname{vec}(\bm{G}(t));\, v_x/48;\, v_y/64;\, g;\, p\bigr]\in\mathbb{R}^{5RC+4},
\end{equation}
with the one-hot grid $\bm{G}\in\{0,1\}^{R\times C\times5}$, the speeds $v_x,v_y$, and the
ground and power-up flags $g,p$. We use $(R,C,r_0,c_0)=(16,20,10,4)$, and $(22,24,12,6)$ for the
taller view. An episode ends when Mario dies (animation 9 or falling below the level), reaches
the goal, makes no progress for 300 steps, or after 2400 steps (80~s). Progress is
$\min\{1, x_{\max}/(256S-48)\}$ for a level of $S$ screens.

\subsection{Reservoir}
\label{sec:methods:res}

The reservoir is a leaky-integrator echo state network~\cite{jaeger2001echo,jaeger2007leaky} with
$N=3000$ neurons,
\begin{equation}
\bm{x}(t) = (\bm{1}-\bm{\lambda})\odot\bm{x}(t-1)
 + \bm{\lambda}\odot\tanh\!\bigl(\bm{W}\bm{x}(t-1) + \Win\bm{u}(t)\bigr),
\label{eq:esn}
\end{equation}
where $\odot$ is the element-wise product. Each neuron has its own leak rate, drawn log-uniformly,
$\ln\lambda_i\sim\mathcal{U}(\ln 0.05, \ln 1)$, so that the reservoir contains both fast
neurons that follow single jumps and slow neurons that integrate over seconds, similar in spirit
to multi-timescale and deep reservoirs~\cite{gallicchio2017deep}. The recurrent matrix $\bm{W}$
has $0.01N^2$ nonzero entries drawn from $\mathcal{N}(0,1/(0.01N))$ at random positions and is
rescaled to spectral radius $\rho=0.9$. The input matrix is spatially local: neuron $i$ is
connected to all five channels of the tiles in a $5\times5$ patch around a randomly chosen
center $(r_i,c_i)$, with weights $\mathcal{N}(0,\sigma^2/|P_i|)$, where $|P_i|$ is the number of
tiles in the patch and $\sigma=1$. The four scalars connect to every neuron with weights
$\mathcal{N}(0,\sigma^2/4)$. Since the map moves with Mario, each neuron acts like a random
convolution filter at a fixed position relative to him. The state starts at zero in every
episode, and all random numbers are drawn from a seeded generator, so a given seed always gives
the same reservoir. We use seeds 0--4 [Sec.~\ref{sec:methods:dagger}].

\subsection{Look-ahead teacher}
\label{sec:methods:teacher}

At a decision the teacher saves the emulator state and evaluates each of six first actions $a$
(right+run, right+run+jump, right+jump, right, none, left), held for four steps and followed by
each of five 30-step continuation macros $m$: keep running; hop (press jump for 12 of every 14
steps); hold a long jump; wait 10 steps, then hop; and a run-up (back up, run, then jump for wide
gaps). The score of $a$ is that of its best continuation,
\begin{equation}
\begin{split}
J(a) = \max_{m}\Bigl[&\Delta x_{\max}(a,m) - 2000\,\mathbb{1}_{\mathrm{dead}}\\
&- 300\,\mathbb{1}_{\mathrm{hurt}} + 3000\,\mathbb{1}_{\mathrm{goal}}\Bigr],
\end{split}
\label{eq:teacher}
\end{equation}
where $\Delta x_{\max}$ is the new progress in pixels and the indicators mark death, loss of a
power-up and reaching the goal during the rollout. A rollout that ends falling below its start
height with no ground in view under Mario is counted as a death, because the pit is often deeper
than the look-ahead. Ties are broken in the order of the list above. A decision costs about
1600 emulated frames (1848 when no rollout ends early); with the stock emulator the teacher plays
about two game steps per second on one CPU core [see Sec.~\ref{sec:methods:impl} for the
speed-ups].

\subsection{Readout and training targets}
\label{sec:methods:readout}

The readout scores the actions as $\bm{s}(t) = \Wout^{\top}\bm{z}(t)$ with
$\bm{z}=[\bm{x};1]\in\mathbb{R}^{3001}$. The agent decides every $h=4$ steps,
$a(t)=\arg\max_a s_a(t)$, and holds the action in between, like the teacher; switching at every
step cut jumps short, because the jump height in SMW depends on how long the button is held.
The targets keep the teacher's full ranking instead of a one-hot label,
\begin{equation}
y_a = 1 + \frac{1}{\kappa}\,\mathrm{clip}\bigl(J(a) - \max_b J(b),\, -\kappa,\, 0\bigr),
\qquad \kappa = 32\ \mathrm{px},
\label{eq:targets}
\end{equation}
so that the best action has target 1, an action two tiles of progress worse (or deadly) has
target 0, and equally good actions share the target 1. Actions the teacher does not try get target
0. The training code weights each sample by $w_n = 1 + c\,(\max_a y_{n,a} - \min_a y_{n,a})$ with
$c=4$, meant to emphasise moments in which the choice matters. Because the two untried actions
always have target 0 and the best action target 1, the spread is 1 for every sample, so in all
runs reported here every sample has the same weight, which cancels from Eq.~\eqref{eq:ridge}: the
readout is ordinary ridge regression. The intended weighting, with the spread taken over the six
tried actions, is evaluated in Sec.~\ref{sec:ablation}. With the Gram matrix
$\bm{G} = \frac1n\sum_n w_n \bm{z}_n\bm{z}_n^{\top}$ and
$\bm{B}=\frac1n\sum_n w_n\bm{z}_n\bm{y}_n^{\top}$, the readout is the ridge solution
\begin{equation}
\Wout = \bigl(\bm{G} + \alpha\,\tfrac{\tr\bm{G}}{3001}\,\bm{D}\bigr)^{-1}\bm{B},
\qquad \bm{D}=\diag(1,\dots,1,0),
\label{eq:ridge}
\end{equation}
where the regularisation is relative to the mean feature energy and the bias is not penalised.
$\bm{G}$ and $\bm{B}$ are accumulated over all rounds, so the data never has to be stored.
In each round $\alpha\in\{0.01, 0.1, 1\}$ is chosen by the progress of the agent playing alone on
the training levels.

\subsection{DAgger with rescues}
\label{sec:methods:dagger}

In round $k=0,1,\dots$ each training level is played once. At every decision the teacher
computes its scores (a label), and the executed action is the teacher's with probability
$\beta_k = 0.5^k$ and the student's otherwise~\cite{ross2011dagger}. With rescues, the emulator
state and the reservoir state are stored every decision; when Mario dies, both are restored to
the snapshot closest to two seconds (60 steps) earlier, the teacher controls the next 80 steps, and
the student then continues. Up to eight rescues are allowed per episode. After each round the
readout is refitted [Eq.~\eqref{eq:ridge}], and the agent is evaluated alone on all training and
held-out levels. We report the round with the best training progress. Each variant is trained
with five reservoirs (seeds 0--4); everything else, including the random choices between teacher
and student, is the same for all of them.

\subsection{Implementation}
\label{sec:methods:impl}

Almost all of the compute is emulation in the teacher's look-ahead. We use a modified build of
stable-retro's snes9x core that skips drawing the picture and synthesizing audio for frames that
nobody observes (the sound CPU keeps running), compiled with link-time and profile-guided
optimization; it is 2.7 times faster per frame than the stock core and leaves the game's RAM
identical. Continuations with a common beginning are simulated once, and the six first actions
of a decision are scored in parallel by a pool of emulator processes shared by all levels. A
reservoir step is a sparse matrix-vector product of about 0.1~ms. None of this changes any
result: training gives bit-identical readouts with and without it. Eight DAgger rounds then take
10--20~min on a 16-thread desktop CPU, against 1.3--1.5~h before.

\subsection{Baselines}

\emph{Hold right + run} presses right and run at every step. \emph{Bunny-hop} presses right+run
and additionally jump for 12 of every 14 steps, the fastest hop pattern in SMW (a jump starts only
on a fresh press). The \emph{teacher} plays alone with the planner above.

\section*{Data availability}
Code, trained readouts, the scripts that produce every figure, and videos of the agent are
available at \url{https://github.com/fekoester/mario-reservoir}. The emulator and the reservoir are
deterministic, so the saved readouts reproduce every number in this article exactly. The game ROM
is not included.

\section*{Competing interests}
The author declares no competing interests. Super Mario World is a trademark of Nintendo. This
work is not affiliated with or endorsed by Nintendo.

\bibliography{references}

\end{document}